\documentclass[10pt,twocolumn,letterpaper]{article}

\usepackage[pagenumbers]{cvpr} 

\usepackage{multirow}
\usepackage{graphicx}
\usepackage[table]{xcolor}

\definecolor{cvprblue}{rgb}{0.21,0.49,0.74}
\usepackage[pagebackref,breaklinks,colorlinks,allcolors=cvprblue]{hyperref}

\def\confName{CVPR}
\def\confYear{2027}

\title{Linguistic Continual Learning for Video Anomaly Detection}

\author{
Zhanjie Wu$^{1}$,
Mingpi Tan$^{2}$,
Miaoqing Wang$^{2}$,
Haowei Liu$^{3}$,
Shuai Huang$^{1}$,\\
Jiankang Zheng$^{2}$,
Jiaxu Leng$^{2}$,
Xinbo Gao$^{1}$\\
$^{1}$Xidian University\\
$^{2}$Chongqing University of Posts and Telecommunications\\
$^{3}$Sun Yat-sen University\\
{\tt\small wuzhanjie66@163.com, lengjx@cqupt.edu.cn}
}

\begin{document}
\maketitle
\begin{abstract}
Existing video anomaly detection (VAD) methods are predominantly developed under static data distributions, limiting their ability to continually adapt to evolving scenes and anomaly patterns in real-world environments. Motivated by the potential of linguistic learning to explicitly extract transferable anomaly experiences, we introduce a Linguistic Continual Video Anomaly Detection (LCVAD) framework, which explores continual adaptation through the evolution of external linguistic knowledge without parameter updates or historical video replay. Specifically, our framework is based on discriminative principle induction and selective reflection. First, we develop a Discriminative Principle Induction Chain (DPIC) to derive transferable principles by identifying essential discriminative conditions, generalizing them with model priors, and assessing necessary applicability boundaries. Second, we introduce Discriminative Principle Reflection (DPR) to assess the sufficiency of discriminative conditions and the appropriateness of applicability boundaries, enabling targeted repair of deficient principles. We systematically evaluate LCVAD on four VAD datasets under two task orders to assess its continual adaptation and knowledge retention capabilities.

\end{abstract}

\section{Introduction}
\label{sec:intro}

\begin{figure}[t]
    \centering
    \includegraphics[width=0.5\textwidth]{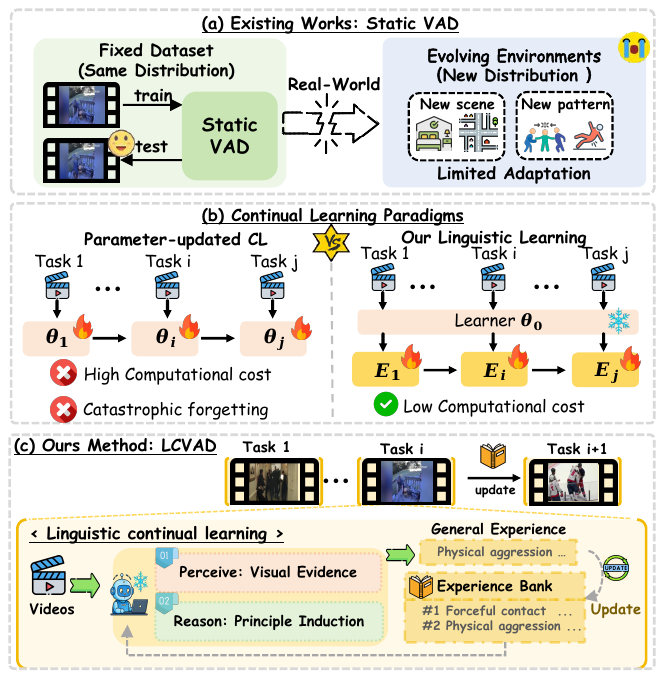}
    \caption{Motivation and overview of LCVAD. (a) Static VAD methods have limited adaptability to evolving environments. (b) Parameter-based continual learning incurs computational costs and risks catastrophic forgetting, while linguistic learning adapts through evolving external knowledge without parameter updates. (c) LCVAD enables continual adaptation by learning and refining discriminative linguistic principles across tasks.}
    \label{fig:intro}
    \vspace{-14pt}
\end{figure}

Video Anomaly Detection (VAD) aims to identify events that deviate from normal behavioral patterns in videos and has broad applications in public safety \cite{realad} and traffic management \cite{yao2022dota}. However, most existing methods \cite{Wu2021LCTR,Wu2020HLnet,leng2025piercingeye} follow a static learning paradigm, where models are trained and evaluated under fixed data distributions. In real-world surveillance deployments, new scenes, normal activities, and anomaly patterns continuously emerge as systems operate and expand to unseen environments, as shown in Fig. \ref{fig:intro}. As a result, knowledge acquired from initial training data gradually becomes insufficient for subsequent detection tasks. Therefore, practical VAD systems need to continually acquire new anomaly-related knowledge while preserving previously acquired detection capabilities.

A straightforward solution is to retrain or fine-tune models on newly collected data. Nevertheless, frequent parameter updates introduce substantial computational overhead and increase the risk of catastrophic forgetting. Recent studies have explored Continual Video Anomaly Detection (CVAD) through incremental normality learning~\cite{doshi2022rethinking} and domain-incremental learning~\cite{hashimoto2026cade}. However, their task settings primarily focus on evolving normal patterns or domain shifts within individual datasets, which cannot effectively capture the heterogeneous scenes and anomaly distributions encountered in real-world surveillance. Besides, although training-free methods \cite{li2024vadtree,zanella2024harnessing} can achieve favorable generalization without fine-tuning model parameters, their manually specified prompts or predefined reasoning strategies confine such generalization to anomaly rules within specific scenarios. They lack the capability to explicitly store and iteratively update persistent anomaly knowledge across sequentially arriving distinct environments.

Importantly, CVAD requires not only adapting to changing visual distributions but also acquiring and reusing transferable anomaly knowledge. Although anomalous events may exhibit different visual appearances across scenes, their identification often relies on shared behavioral characteristics and contextual conditions. For instance, physical aggression may exhibit similar behavioral cues across campuses, streets, and shopping malls, while its interpretation still depends on the surrounding context. This motivates us to explore linguistic learning, which can explicitly represent behavioral cues and contextual conditions as interpretable and editable knowledge for cross-scene reuse. Recent methods \cite{leng2026linguistic,ye2025vera} has demonstrated the potential of learning linguistic knowledge for VAD without updating model parameters.
However, the reliability of acquired linguistic knowledge remains a key challenge for extending linguistic learning to CVAD. A single video provides limited discriminative evidence, and anomalous behaviors often co-occur with scene backgrounds and other incidental cues. Directly generalizing such observations may mistake these incidental features for essential anomaly conditions. Moreover, induced principles may lack sufficient discriminative support or have inappropriate applicability boundaries, limiting their transferability to subsequent environments. Therefore, linguistic continual learning requires not only accumulating experiences but also inducing reliable discriminative principles and selectively refining their applicability.

To address these challenges, we introduce Linguistic Continual Video Anomaly Detection (LCVAD), which investigates continual adaptation through the progressive evolution of linguistic knowledge, as shown in Fig. \ref{fig:intro}. Under this setting, video data arrive sequentially from evolving environments, requiring models to acquire new knowledge while retaining existing detection capabilities. We propose a linguistic continual learning framework that requires neither parameter updates nor historical video replay. Specifically, we design a Discriminative Principle Induction Chain (DPIC) to extract key discriminative conditions from local video observations and leverage the prior knowledge of large language models to generalize them into transferable principles with appropriate applicability boundaries. Furthermore, we propose Discriminative Principle Reflection (DPR) to identify deficiencies in discriminative conditions and applicability boundaries, enabling targeted corrections while preserving valid knowledge. Finally, the refined principles are integrated into an external linguistic principle bank for continual accumulation and reuse, facilitating adaptation to evolving scenes and anomaly patterns.

The main contributions are summarized as follows: 
1) We formulate LCVAD, extending linguistic learning to CVAD, enabling persistent accumulation and reuse of anomaly knowledge across evolving environments without parameter updates or historical video replay. 
2) We propose a Discriminative Principle Induction Chain (DPIC), which extracts discriminative conditions from video observations and leverages LLM prior knowledge to derive transferable anomaly principles with explicit applicability boundaries. 
3) We develop Discriminative Principle Reflection (DPR), which diagnoses and selectively refines deficiencies in accumulated principles while preserving valid knowledge, ensuring reliable knowledge evolution across environments.

\section{Related Works}
\label{sec:releted_works}
\subsection{Video Anomaly Detection}

VAD aims at localizing the abnormal events in videos. Traditional VAD methods fall into two paradigms based on training supervision: semi-supervised VAD~\cite{liu2018future,hu2025noise,ristea2024self,yan2023feature}, which learns normal patterns from normal videos to identify deviations, and weakly supervised VAD~\cite{realad,vadclip,pu2024learning,leng2024beyond,leng2025piercingeye}, which leverages video-level labels to learn discriminative representations of normal and abnormal events.
Recent advances in multimodal large language models have facilitated semantic understanding and reasoning in VAD. Existing approaches mainly follow two paradigms: training-free methods~\cite{zanella2024harnessing,li2024vadtree,lin2026unified,shao2025eventvad} leverage pretrained knowledge without parameter updates, while training-based methods~\cite{zhang2025holmes,huang2026vad,tang2024hawk,du2024uncovering} enhance anomaly understanding and reasoning through instruction tuning or reinforcement learning.
Despite these advances, existing VAD methods primarily operate under static task settings, requiring additional training or relying on fixed pretrained knowledge. However, evolving surveillance environments demand continuous adaptation while preserving previously 
acquired knowledge, motivating CVAD.

\subsection{Continual Learning}
Continual learning (CL) aims to incrementally acquire knowledge from sequential tasks while retaining previously learned capabilities, addressing the challenge of catastrophic forgetting. It has been widely explored in computer vision tasks, including image classification~\cite{wang2022learning,wang2022dualprompt,gao2024consistent}, object detection~\cite{kim2024sddgr,shmelkov2017incremental}, and person re-identification~\cite{sun2022patch,pu2021lifelong,xu2025dask}. 
Recent studies have explored CVAD through incremental normality learning~\cite{doshi2022rethinking} and domain-incremental learning~\cite{hashimoto2026cade}. However, their task settings primarily focus on evolving normal patterns or domain shifts within individual datasets, which cannot fully capture the heterogeneous scenes and anomaly distributions encountered in real-world surveillance. To address this limitation, we investigate cross-dataset CVAD to simulate the evolution of real-world data, where models must continuously acquire new anomaly knowledge while preserving learned capabilities.

\begin{figure*}[t]
    \centering
    \includegraphics[width=1\textwidth]{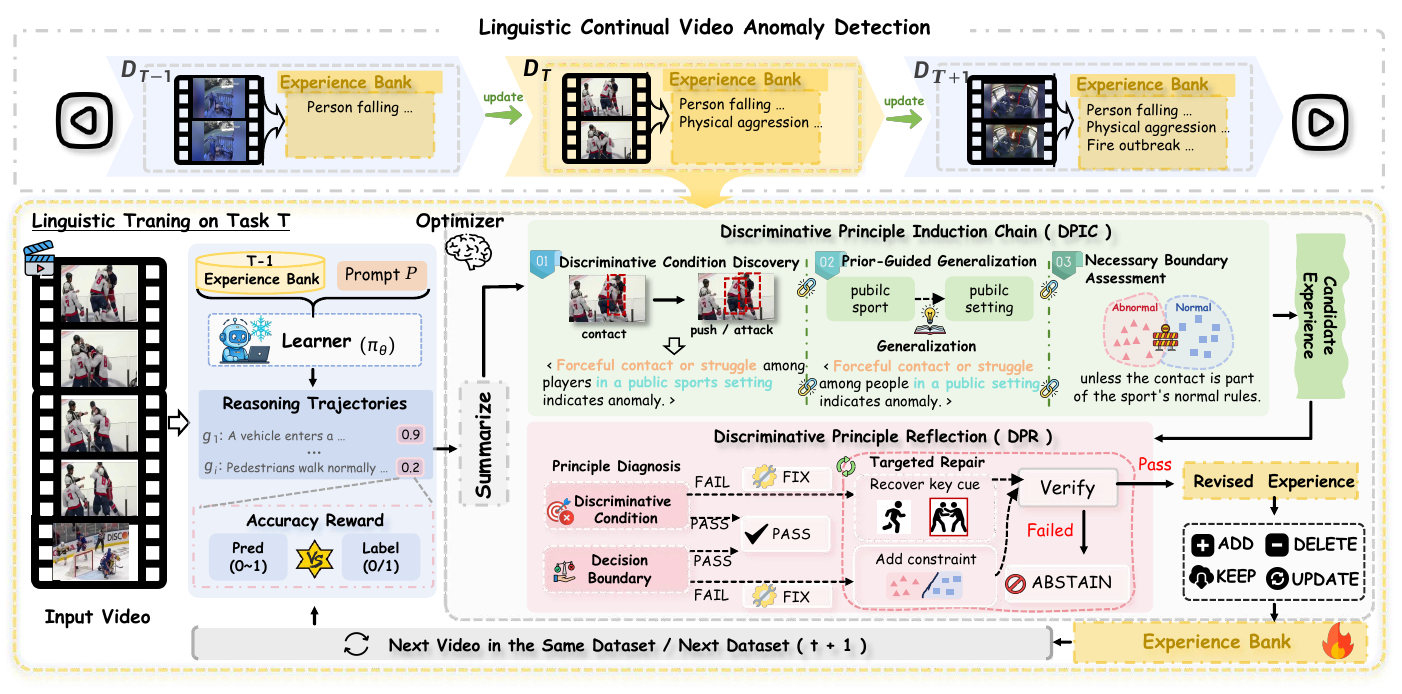}
    \caption{Overview of the proposed LCVAD framework. LCVAD continually evolves an external linguistic principle bank across sequential VAD tasks without parameter updates or historical video replay. For each training video, the frozen Learner generates reasoning trajectories with numerical feedback. DPIC induces transferable discriminative principles through condition discovery, prior-guided generalization, and boundary assessment, while DPR diagnoses and selectively repairs deficient principles. The resulting candidates undergo final curation to update the principle bank for subsequent learning and inference.}
    \label{fig:framework}
    \vspace{-10pt}
\end{figure*}
\subsection{Verbalized Learning}

Verbalized machine learning (VML)\cite{xiao2025verbalized} introduces a learning paradigm that optimizes natural language parameters through interactions between learners and optimizers, rather than gradient-based updates. Related linguistic learning approaches have also demonstrated effectiveness in reasoning and decision-making tasks\cite{shinn2023reflexion,zhao2024expel}. In VAD, VERA~\cite{ye2025vera} learns guiding questions to focus on anomaly cues, while LRPO~\cite{leng2026linguistic} further optimizes general and scenario-specific linguistic experiences to guide anomaly reasoning. This paradigm is particularly suitable for CVAD, as linguistic knowledge can be continuously updated without modifying model parameters. 
However, existing methods are primarily designed for static VAD settings, without explicitly considering the preservation of essential discriminative conditions and appropriate applicability boundaries during sequential knowledge evolution. To address this limitation, we propose LCVAD, which enables reliable continual learning through discriminative principle induction and reflection.

\section{Methodology}
\label{sec:method}


\subsection{Problem Definition and Formulation}
\label{sec:problem}

Conventional video anomaly detection (VAD) primarily
operates under static data distributions, limiting its
adaptability to evolving surveillance environments.
CVAD therefore requires learning emerging
anomaly patterns while preserving previously acquired
discriminative knowledge.
We consider a sequence of tasks
$\mathcal{D}_1 \rightarrow \mathcal{D}_2 \rightarrow
\cdots \rightarrow \mathcal{D}_T$,
where each task
$\mathcal{D}_t=\{(V_i^t,y_i^t)\}_{i=1}^{N_t}$
contains $N_t$ training videos, with $V_i^t$ denoting
the $i$-th video and $y_i^t\in\{0,1\}$ indicating
its normal or anomalous label.
In conventional continual learning, model parameters
are sequentially optimized as
$\theta^t=\mathcal{U}(\theta^{t-1},\mathcal{D}_t)$,
where $\mathcal{U}$ denotes the parameter update process.
The objective is to adapt to newly encountered tasks
while maintaining performance on previously learned ones,
without accessing historical training data.

Unlike parameter-based continual learning, we explore
a linguistic continual learning paradigm that maintains
frozen model parameters and instead evolves a compact
external experience bank
$\mathcal{E}^t=\{e_m^t\}_{m=1}^{M_t}$,
where $M_t\leq M_{\max}$.
Each experience captures a reusable principle for anomaly discrimination.
By progressively updating
$\mathcal{E}^{t-1}\rightarrow\mathcal{E}^t$,
our paradigm aims to acquire and preserve transferable
knowledge without parameter updates or historical
video replay.


\subsection{Linguistic Continual Learning Paradigm}
\label{sec:paradigm}

\noindent\textbf{Overview.}
As illustrated in Fig.~\ref{fig:framework}, our framework
consists of a frozen VLM Learner $\mathcal{L}_{\theta}$,
a frozen LLM Optimizer $\mathcal{O}_{\phi}$,
and an evolving linguistic experience bank $\mathcal{E}$.
Through iterative reasoning and experience optimization,
DPIC induces transferable discriminative principles,
while DPR diagnoses and repairs unreliable ones.
The experience bank progressively evolves across
sequential VAD tasks, adapting the Learner's reasoning
to emerging anomaly scenarios without parameter updates
or historical video replay.\\
\noindent\textbf{Experience-Guided Reasoning.}
For each incoming video $V_i^t$, we uniformly sample
a set of frames $X_i^t=\mathcal{S}(V_i^t)$.
Given the current experience bank
$\mathcal{E}_{t,i-1}$, the frozen Learner generates
$K$ reasoning trajectories:
\begin{equation}
\mathcal{G}_i^t = \{g_{i,k}^t\}_{k=1}^{K}, \quad
g_{i,k}^t \sim
\pi_{\theta_0}\left(
\cdot \mid X_i^t, P, \mathcal{E}_{t,i-1}
\right),
\label{eq:learner_rollouts}
\end{equation}
where $P$ is the reasoning prompt and $\theta_0$
denotes the fixed pretrained parameters.
Each trajectory contains a reasoning process,
an anomaly prediction, and an anomaly score
$s_{i,k}^t\in[0,1]$.
To evaluate the generated trajectories, we compute
an accuracy-based reward using the video-level label
$y_i^t\in\{0,1\}$ and the predicted anomaly score
$s_{i,k}^t$:
\begin{equation}
r_{i,k}^t =
y_i^t s_{i,k}^t +
(1-y_i^t)(1-s_{i,k}^t).
\label{eq:accuracy_reward}
\end{equation}
We further obtain group-relative advantages
$\{a_{i,k}^t\}_{k=1}^{K}$ by standardizing
the rewards within each group reflecting prediction performance rather than reasoning correctness.

\noindent\textbf{Discriminative Experience Optimization.}
Given the reasoning trajectories and their evaluation
feedback, we define the scored trajectory group as
$\mathcal{Q}_i^t =
\{(g_{i,k}^t,r_{i,k}^t,a_{i,k}^t)\}_{k=1}^{K}$.
The frozen Optimizer generates trajectory summaries:
\begin{equation}
\mathcal{H}_i^t =
\Phi_{\mathrm{opt}}
\left(\mathcal{Q}_i^t,P_{\mathrm{sum}}\right),
\label{eq:trajectory_summary}
\end{equation}
where $\mathcal{H}_i^t=\{h_{i,k}^t\}_{k=1}^{K}$
contains the key observations, reasoning processes,
prediction outcomes, and evaluation feedback.
Building upon this summaries, we introduce
DPIC and DPR to induce and refine transferable
discriminative principles.
Specifically, DPIC identifies key discriminative
conditions, generalizes them across scenes, and
determines necessary decision boundaries.
DPR further examines these conditions and boundaries,
selectively preserving valid principles, repairing
identified defects, or rejecting unreliable candidates.
The process is formulated as
\begin{equation}
\begin{aligned}
(\mathcal{I}_i^t,\widetilde{e}_i^t)
&=\operatorname{DPIC}_{\phi}
(\mathcal{H}_i^t,\mathcal{F}_i^t,\mathcal{E}_{t,i-1}),\\
(\widehat{e}_i^t,z_i^t)
&=\operatorname{DPR}_{\phi}
(\widetilde{e}_i^t,\mathcal{I}_i^t,\mathcal{F}_i^t),
\end{aligned}
\label{eq:discriminative_optimization}
\end{equation}
where $\mathcal{F}_i^t=(\mathcal{Q}_i^t,y_i^t)$
collects the reasoning feedback and ground-truth label.
Here, $\mathcal{I}_i^t$ denotes the structured induction
record, $\widetilde{e}_i^t$ is the candidate principle,
and $\widehat{e}_i^t$ is the reviewed principle,
with $z_i^t$ denoting the reflection decision.

\noindent\textbf{Continual Experience Evolution.}
Given the reviewed principle $\widehat{e}_i^t$ and the current
experience bank $\mathcal{E}_{t,i-1}$, the Optimizer generates
candidate update proposals, which are further evaluated by
a final curator for correctness, applicability, and redundancy.
Specifically, these operations modify individual principles
rather than rewriting the entire experience bank.
\texttt{ADD} introduces a new transferable principle when
the existing bank lacks essential discriminative knowledge;
\texttt{UPDATE} refines an existing principle by improving
its discriminative conditions or decision boundaries;
\texttt{DELETE} removes redundant or unreliable principles
that may mislead subsequent reasoning; and
\texttt{KEEP} preserves the current bank when no justified
modification is necessary.
The experience bank is then updated by
\begin{equation}
\mathcal{E}_{t,i} =
\operatorname{Update}
\left(\mathcal{E}_{t,i-1},\Delta\mathcal{E}_i^t\right),
\label{eq:experience_update}
\end{equation}
where $\Delta\mathcal{E}i^t$ denotes the final update instruction, subject to the capacity constraint $|\mathcal{E}{t,i}|\leq M_{\max}$. The updated bank guides subsequent reasoning and is carried forward to future tasks, enabling continual adaptation without parameter updates or historical video replay.
\par\noindent\textbf{Inferencce.} 
After each learning stage, the updated linguistic experience bank is fixed for evaluation. Given a test video $V$, we uniformly sample $L$ frames to obtain $X=\mathcal{S}(V)$. The sampled frames, task prompt $P$, and current experience bank $\mathcal{E}^t$ are fed into the frozen Learner to generate an anomaly reasoning response:
$o = \Phi_{\mathrm{learner}}(X,P,\mathcal{E}^t).$


\subsection{Discriminative Principle Induction Chain}
\label{sec:dpic}

Directly extracting linguistic experiences from video-specific
reasoning may retain irrelevant details, while excessive
generalization may overlook key discriminative conditions.
To address this issue, we propose Discriminative Principle
Induction Chain (DPIC), which transforms local reasoning
into transferable principles through three structured steps:
discriminative condition discovery, prior-guided generalization,
and necessary boundary assessment.

\noindent\textbf{Discriminative Condition Discovery.}
Given the trajectory summaries $\mathcal{H}_i^t$ and
reasoning feedback $\mathcal{F}_i^t$, DPIC compares
the underlying reasoning across trajectories to identify
key discriminative conditions.
Specifically, it examines behavioral, relational,
contextual, and temporal evidence supporting anomaly
judgments, while identifying insufficient or misleading
cues that may lead to incorrect conclusions.
This process yields
\begin{equation}
c_i^t =
\operatorname{Discover}_{\phi}
\left(\mathcal{H}_i^t,\mathcal{F}_i^t\right),
\label{eq:condition_discovery}
\end{equation}
where $c_i^t$ denotes the key discriminative condition.

\noindent\textbf{Prior-Guided Generalization.}
Although the discovered conditions explain the current
video, they may still depend on incidental objects,
actors, or scene details.
We therefore leverage the pretrained knowledge of the
frozen Optimizer to generalize these conditions into
transferable concepts.
Unlike unconstrained semantic abstraction, DPIC explicitly
distinguishes essential discriminative information from
removable instance-specific details.
To this end, we construct a structured generalization
record: $\Gamma_i^t =
\left(
\bar{c}_i^t,
p_i^t,
u_i^t
\right),$ where $\bar{c}_i^t$ represents the generalized
discriminative condition, $p_i^t$ identifies the
essential judgment information that must be preserved,
and $u_i^t$ specifies incidental details that should
be excluded.
By explicitly accounting for both preserved and
removed information, DPIC seeks to improve cross-scene
transferability without weakening anomaly discrimination.

\noindent\textbf{Necessary Boundary Assessment.}
Despite preserving key discriminative information,
generalized conditions may remain overly broad or
unnecessarily restrictive.
DPIC therefore further assesses whether additional
decision boundaries are required to maintain reliable
anomaly discrimination:
\begin{equation}
b_i^t =
\begin{cases}
b_i^{t,\mathrm{nec}},
& \text{if an additional boundary is necessary},\\
\varnothing,
& \text{otherwise},
\end{cases}
\label{eq:boundary_assessment}
\end{equation}
where $b_i^{t,\mathrm{nec}}$ denotes an additional
restriction to prevent incorrect judgments.
Unnecessary scene-specific restrictions are avoided
to preserve the principle's applicability.

Finally, the generalized condition and its optional
decision boundary are synthesized into a candidate
principle $\widetilde{e}_i^t$, accompanied by a
structured induction record:
\begin{equation}
\mathcal{I}_i^t =
\left(c_i^t,\Gamma_i^t,b_i^t\right).
\label{eq:induction_record}
\end{equation}
The induction record captures the discovered discriminative condition, generalization decisions, and applicability boundaries, providing a structured basis for subsequent principle reflection and targeted repair.


\subsection{Discriminative Principle Reflection}
\label{sec:dpr}

Although DPIC generates transferable discriminative
principles, the resulting candidates may still contain
insufficient discriminative conditions or inappropriate
decision boundaries.
To address these issues, we propose Discriminative
Principle Reflection (DPR), which identifies specific
defects and performs targeted repair while preserving
valid discriminative knowledge.

\noindent\textbf{Principle Diagnosis.}
Given the candidate principle $\widetilde{e}_i^t$,
its structured induction record $\mathcal{I}_i^t$,
and reasoning feedback $\mathcal{F}_i^t$, DPR evaluates
two complementary criteria:
(1) \textit{Discriminative Condition Sufficiency},
which examines whether the identified conditions
adequately support the anomaly judgment;
and (2) \textit{Decision Boundary Appropriateness},
which assesses whether the principle is overly
generalized or unnecessarily restricted.
The diagnosis is formulated as
\begin{equation}
(\mathbf{q}_i^t,\Lambda_i^t)
=
\operatorname{Diagnose}_{\phi}
(\widetilde{e}_i^t,\mathcal{I}_i^t,\mathcal{F}_i^t),
\label{eq:dpr_diagnosis}
\end{equation}
where $\mathbf{q}_i^t=(q_{i,c}^t,q_{i,b}^t)
\in\{0,1\}^2$ indicates whether each criterion
is satisfied, and $\Lambda_i^t$ identifies
the defective fields requiring correction.
Principles satisfying both criteria are preserved,
while candidates with identifiable and repairable
defects proceed to targeted repair.

\noindent\textbf{Diagnosis-Guided Targeted Repair.}
Rather than rewriting the entire principle, DPR selectively modifies
the defective components identified by
$\Lambda_i^t$ while retaining valid knowledge.
For insufficient discriminative conditions,
it revisits the supporting evidence to recover
missing or incorrect judgment conditions.
For inappropriate decision boundaries, it removes
incidental restrictions or restores essential
applicability conditions.
When both criteria fail, condition defects are
addressed before reconsidering the corresponding
boundaries.

To formalize this selective editing mechanism,
let $\mathcal{R}_i^t=
(\mathcal{I}_i^t,\widetilde{e}_i^t)$ denote
the structured candidate representation.
The repaired representation satisfies
\begin{equation}
\mathcal{R}_i^{t,*}[j]=
\begin{cases}
\mathcal{R}_i^{t,\mathrm{rev}}[j],
& j\in\Lambda_i^t,\\
\mathcal{R}_i^t[j],
& j\notin\Lambda_i^t,
\end{cases}
\label{eq:targeted_repair}
\end{equation}
where $\mathcal{R}_i^{t,\mathrm{rev}}$ denotes
the proposed revision and $j$ indexes
the structured fields.
The defect set $\Lambda_i^t$ also includes
any dependent fields requiring consistent updates.
Thus, DPR restricts modifications to defective
and necessary associated components, avoiding
unnecessary changes to valid discriminative knowledge.
DPR further verifies defect resolution, absence of new defects, evidence grounding, and consistency with the induction record. The final reviewed principle is determined by
\begin{equation}
(\widehat{e}_i^t,z_i^t)=
\begin{cases}
(\widetilde{e}_i^t,\texttt{PASS}),
& \text{if both criteria pass},\\
(e_i^{t,*},\texttt{FIX}),
& \text{if all repair checks pass},\\
(\varnothing,\texttt{ABSTAIN}),
& \text{otherwise},
\end{cases}
\label{eq:dpr_selection}
\end{equation}
where $z_i^t$ denotes the reflection decision. 

\section{Experiment}
\label{experiment}

\begin{table*}[t]
\centering
\caption{
Comparison of different learning paradigms for CVAD under two task orders. Results are evaluated after the final stage.
JointTrain is reported as an offline reference.
Excluding JointTrain, the best and second-best results are shown
in bold and underlined, respectively.
}
\vspace{-6pt}
\label{tab:continual_comparison}

\setlength{\tabcolsep}{4pt}
\renewcommand{\arraystretch}{1.15}

\resizebox{\textwidth}{!}{
\begin{tabular}{l*{10}{c}}
\toprule

\multirow{2}{*}{\textbf{Method}}
& \multicolumn{5}{c}{\textit{Order 1}}
& \multicolumn{5}{c}{\textit{Order 2}} \\

\cmidrule(lr){2-6}
\cmidrule(lr){7-11}

& \textbf{MSAD}
& \textbf{ShanghaiTech}
& \textbf{UCF-Crime}
& \textbf{XD-Violence}
& \textbf{mAUC}
& \textbf{UCF-Crime}
& \textbf{ShanghaiTech}
& \textbf{XD-Violence}
& \textbf{MSAD}
& \textbf{mAUC} \\

\midrule

\multicolumn{11}{c}{
\textit{Parameter-Based CVAD}
} \\

VadCLIP + SFT
& 70.60 & 67.73 & 73.78 & \textbf{91.22} & 75.83
& 72.59 & 74.87 & \underline{89.40} & 82.74 & 79.90 \\

VadCLIP + LwF
& 75.99 & \underline{84.92} & \textbf{78.71} & 86.60 & \underline{81.56}
& \underline{75.52} & 66.08 & 77.40 & 74.60 & 73.40 \\

VadCLIP + EWC
& 80.74 & 71.94 & 73.96 & 90.85 & 79.37
& 73.64 & \underline{78.41} & 87.55 & 82.91 & \underline{80.63} \\

VadCLIP + JointTrain
& 87.32 & 93.42 & 78.90 & 90.87 & 87.63
& 78.90 & 93.42 & 90.87 & 87.32 & 87.63 \\

\addlinespace[3pt]

UR-DMU + SFT
& 62.59 & 78.51 & 71.50 & 85.66 & 74.57
& 52.90 & 65.04 & 59.86 & \underline{83.57} & 65.34 \\

UR-DMU + LwF
& 69.00 & \textbf{93.19} & 72.04 & 75.77 & 77.50
& 45.18 & 54.01 & 57.41 & 30.32 & 46.73 \\

UR-DMU + EWC
& 57.60 & 67.60 & 71.25 & 87.14 & 70.90
& 52.59 & 69.96 & 69.22 & 83.56 & 68.83 \\

UR-DMU + JointTrain
& 85.94 & 95.99 & 83.87 & 91.61 & 89.35
& 83.87 & 95.99 & 91.61 & 85.94 & 89.35 \\

\midrule

\multicolumn{11}{c}{
\textit{Frozen VLMs}
} \\

ZS CLIP \cite{radford2021CLIP}
& 32.73 & 60.90 & 53.16 & 38.21 & 46.25
& 53.16 & 60.90 & 38.21 & 32.73 & 46.25 \\

LLaVA-1.5 \cite{liu2024improved}
& 76.99 & 59.60 & 72.84 & 79.62 & 72.26
& 72.84 & 59.60 & 79.62 & 76.99 & 72.26 \\

InternVL3.5-8B \cite{wang2025internvl3}
& 82.73 & 57.36 & 74.26 & 80.25 & 73.65
& 74.26 & 57.36 & 80.25 & 82.73 & 73.65 \\

\midrule

\multicolumn{11}{c}{
\textit{Linguistic Continual Learning}
} \\

LRPO \cite{leng2026linguistic}
& \underline{85.12} & 59.30 & 72.43 & 90.81 & 76.92
& 71.69 & 61.10 & 88.89 & 83.22 & 76.23 \\

\textbf{LCVAD (Ours)}
& \textbf{88.79}
& 74.25
& \underline{78.11}
& \underline{91.18}
& \textbf{83.08}
& \textbf{78.23}
& \textbf{79.17}
& \textbf{91.09}
& \textbf{86.62}
& \textbf{83.78} \\

\bottomrule
\end{tabular}
}
\end{table*}

\subsection{Experimental Setup}
\noindent\textbf{Datasets.}
We evaluate LCVAD on four VAD benchmarks: MSAD \cite{zhu2024advancing}, ShanghaiTech (SH) \cite{luo2017revisit}, UCF-Crime (UCF) \cite{realad}, and XD-Violence (XD) \cite{Wu2020HLnet}. Since the order of incoming tasks is generally unknown in real-world scenarios, we consider two representative task sequences to investigate the influence of learning order. \textit{Order 1}: MSAD $\rightarrow$ SH $\rightarrow$ UCF $\rightarrow$ XD; and \textit{Order 2}: UCF $\rightarrow$ SH $\rightarrow$ XD $\rightarrow$ MSAD. Detailed dataset descriptions are provided in the Appendix. \\
\noindent\textbf{Evaluation Metrics.}
Following standard VAD protocols,  we report the area under the receiver operating characteristic curve (AUC) and mean AUC (mAUC) on all four datasets to assess overall performance. We further adopt Average Forgetting (AF) \cite{chaudhry2018riemannian} and Forward Transfer (FWT) \cite{lopezpaz2017gem} to evaluate knowledge retention and transfer, respectively. Following prior work, we additionally report Average Precision (AP) on XD-Violence in the Appendix.

\noindent\textbf{Implementation Details.}
We adopt InternVL3.5-8B \cite{wang2025internvl3} as the Learner VLM and GPT-OSS-20B \cite{agarwal2025gpt} as the Optimizer LLM. To reduce the computational cost of continual experience learning, we randomly select 100 training videos from each dataset, ensuring a balanced distribution of normal and anomalous samples and diverse anomaly categories. During training, we uniformly sample 8 frames per video for UCF-Crime and 16 frames for the other datasets, generating $K=4$ reasoning trajectories. The experience bank is limited to $M_{\max}=30$ linguistic principles. During inference, we sparsely sample $L=4$ frames per sliding window at a temporal interval of 16 frames. All experiments are conducted on two NVIDIA A100 GPUs. 
Additional implementation details are provided in the Appendix.
\begin{figure}[t]
    \centering   
\includegraphics[width=0.5\textwidth]{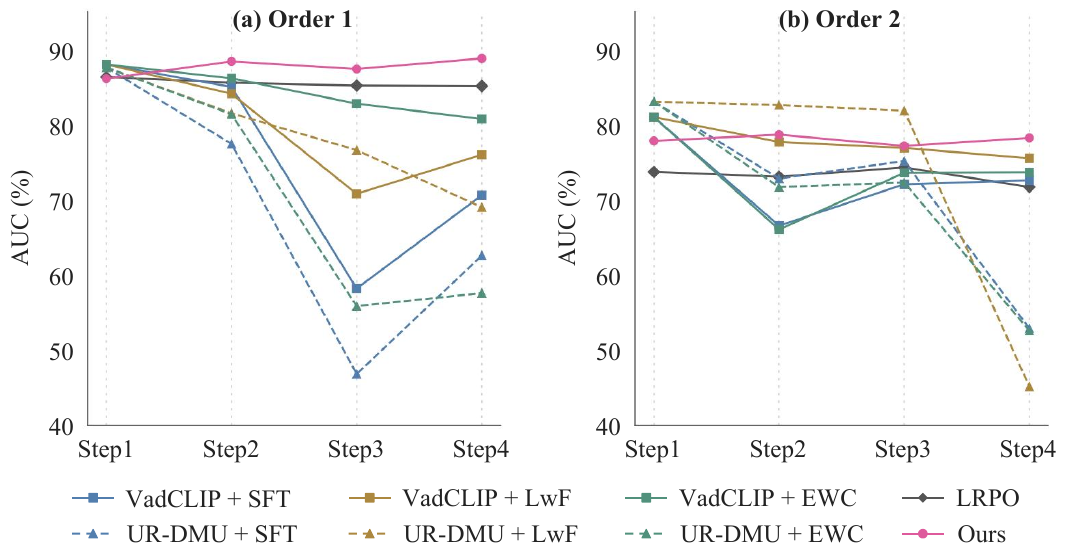}
    \caption{First-task performance retention across successive learning stages under two task orders.}
    \label{fig:forgetting}
    \vspace{-14pt}
\end{figure}

\subsection{Comparison with State-of-the-Art} 
\noindent\textbf{Results on CVAD.}
Table~\ref{tab:continual_comparison} presents the performance comparison under two task orders. For parameter-based methods, we adopt VadCLIP \cite{vadclip} and UR-DMU \cite{zhou2023dual} as representative VAD backbones, incorporating sequential fine-tuning (SFT) and conventional continual learning strategies, including LwF \cite{li2017learning} and EWC \cite{kirkpatrick2017overcoming}. We also include joint training as an offline reference, alongside frozen VLMs and the linguistic continual learning baseline LRPO \cite{leng2026linguistic}. As shown, LCVAD consistently outperforms LRPO across all four datasets, achieving mAUC improvements of 6.16 and 7.55 percentage points under Orders 1 and 2, respectively. Notably, the gains on ShanghaiTech reach 14.95 and 18.07 points, demonstrating the effectiveness of discriminative principle optimization. Furthermore, LCVAD substantially outperforms frozen VLMs and achieves competitive performance against parameter-based continual learning methods without parameter updates or historical video replay. 

\par\noindent\textbf{Knowledge Retention and Forward Transfer.}
Fig.\ref{fig:forgetting} illustrates the first-task performance across successive learning stages. While several parameter-based methods exhibit substantial performance degradation, LCVAD maintains stable AUC under both task orders. This observation is further supported by Table \ref{tab:af_fwt}, where LCVAD achieves significantly lower AF than LRPO, reducing AF from 5.70 to 0.65 under \textit{Order 1} and from 5.38 to 0.60 under \textit{Order 2}.
Furthermore, LCVAD achieves higher FWT than LRPO, improving from 3.37 to 5.26 under \textit{Order 1} and from 4.94 to 5.75 under \textit{Order 2}. These results indicate that discriminative linguistic principles not only help preserve previously acquired knowledge but also facilitate its transfer to unseen tasks, demonstrating the effectiveness of LCVAD in continual knowledge retention and transfer.
\begin{table}[t]
\centering
\caption{
Comparison of AF$\downarrow$ and forward transfer (FWT$\uparrow$) under two task orders for linguistic continual learning methods.
}
\vspace{-6pt}
\label{tab:af_fwt}
\setlength{\tabcolsep}{4pt}
\renewcommand{\arraystretch}{0.95}
\resizebox{\columnwidth}{!}{
\begin{tabular}{lcccc}
\toprule
\textbf{Method}
& \textit{Order 1} \textbf{AF$\downarrow$}
& \textit{Order 1} \textbf{FWT$\uparrow$}
& \textit{Order 2} \textbf{AF$\downarrow$}
& \textit{Order 2} \textbf{FWT$\uparrow$} \\
\midrule
LRPO
& 5.70 & 3.37 & 5.38 & 4.94 \\
\textbf{LCVAD (Ours)}
& \textbf{0.65} & \textbf{5.26}
& \textbf{0.60} & \textbf{5.75} \\
\bottomrule
\end{tabular}
}
\vspace{-12pt}
\end{table}

\par\noindent\textbf{Comparison with Training-Free VAD Methods.}
Unlike frozen VLM baselines relying on pretrained knowledge, training-free VAD methods adpot specialized inference strategies to enhance anomaly detection without parameter updates. For evaluation under the CVAD setting, we use the final task’s prior knowledge as a fixed reference across all four datasets. Notably, their strong performance on UCF-Crime suggests that fixed priors can effectively capture certain anomaly patterns, but such advantages do not consistently extend to heterogeneous datasets. In contrast, LCVAD continually acquires and refines discriminative linguistic principles across tasks. As shown in Table~\ref{tab:training_free}, LCVAD achieves 83.08\% mAUC, outperforming VADTree by 4.66\%, with notable gains on ShanghaiTech. These results highlight the benefits of evolving linguistic knowledge for adapting to diverse anomaly distributions.
\begin{table}[t]
\centering
\caption{
Comparison with training-free VAD methods.
LCVAD is evaluated after the final learning stage
under \textit{Order 1}.
}
\vspace{-6pt}
\label{tab:training_free}

\setlength{\tabcolsep}{4pt}
\renewcommand{\arraystretch}{0.95}

\resizebox{\columnwidth}{!}{
\begin{tabular}{lccccc}
\toprule
\textbf{Method}
& \textbf{MSAD}
& \textbf{SH}
& \textbf{UCF}
& \textbf{XD}
& \textbf{mAUC (\%)} \\
\midrule

LAVAD \cite{zanella2024harnessing}
& 83.56 & 53.83 & 79.38 & 85.36
& 75.53 \\

VADTree \cite{li2024vadtree}
& 85.83 & 52.86 & \textbf{84.54}
& 90.44
& 78.42 \\

\midrule

\textbf{LCVAD (Ours)}
& \textbf{88.79}
& \textbf{74.25}
& 78.11
& \textbf{91.18}
& \textbf{83.08} \\

\bottomrule
\end{tabular}
}
\vspace{-6pt}
\end{table}

\subsection{Ablation Studies}
\noindent\textbf{Effect of Components.}
We conduct ablation studies to evaluate the effectiveness of DPIC and DPR. As shown in Table~\ref{tab:ablation}, introducing DPIC improves mAUC from 76.92\% to 82.53\%, demonstrating the effectiveness of discriminative principle induction over direct experience generation. Furthermore, conventional direct reflection reduces performance to 78.73\%, suggesting that unconstrained principle refinement may introduce unreliable modifications. In contrast, our DPR further improves mAUC to 83.08\% by explicitly assessing discriminative conditions and decision boundaries to guide targeted repairs. These results validate the effectiveness of DPIC and DPR in learning and refining discriminative linguistic principles.

\begin{table}[t]
\centering
\caption{
Ablation studies of DPIC and DPR under
\textit{Order 1}.
}
\vspace{-8pt}
\label{tab:ablation}

\setlength{\tabcolsep}{4pt}
\renewcommand{\arraystretch}{0.95}

\begin{tabular}{cc|cc|c}
\toprule

\textbf{Direct}
& \textbf{DPIC}
& \textbf{Direct}
& \textbf{DPR}
& \textbf{mAUC (\%)} \\

\midrule

$\checkmark$ & & & & 76.92 \\

& $\checkmark$ & & & 82.53 \\

& $\checkmark$ & $\checkmark$ & & 78.73 \\

& $\checkmark$ & & $\checkmark$ & \textbf{83.08} \\

\bottomrule
\end{tabular}
\vspace{-10pt}
\end{table}

\par\noindent\textbf{Backbone Sensitivity and Generalization.}
Table~\ref{tab:backbone_generalization} evaluates LCVAD with different Learner and Optimizer backbones. LCVAD consistently improves mAUC across all configurations, demonstrating its applicability to different frozen models. The largest gain of 6.16 percentage points is achieved with our default configuration, InternVL3.5-8B and GPT-OSS-20B. Although gains vary across backbones, the consistent improvements demonstrate that LCVAD is not restricted to a specific model configuration.

\par\noindent\textbf{Effect of Experience Bank Capacity.}
Table~\ref{tab:bank_capacity} examines the impact of bank capacity $M_{\max}$. LCVAD achieves the highest 83.08\% mAUC with $M_{\max}=30$, exhibiting a moderate-is-best trend. A smaller bank may limit knowledge coverage, while a larger one may introduce redundant or noisy principles that interfere with anomaly reasoning.

\begin{table}[t]
\centering
\caption{
Backbone generalization under \textit{Order 1}.
}
\vspace{-8pt}
\label{tab:backbone_generalization}

\setlength{\tabcolsep}{5pt}
\renewcommand{\arraystretch}{0.9}

\resizebox{\columnwidth}{!}{
\begin{tabular}{lllcc}
\toprule
\textbf{Learner}
& \textbf{Optimizer}
& \textbf{Method}
& \textbf{mAUC (\%)}\\
\midrule

\multirow{2}{*}{InternVL3.5-4B}
& \multirow{2}{*}{GPT-OSS-20B}
& Baseline
& 74.51 \\
& & LCVAD (Ours)
& \textbf{76.24} \\

\midrule

\multirow{2}{*}{InternVL3.5-8B}
& \multirow{2}{*}{Qwen3-14B \cite{yang2025qwen3}}
& Baseline
& 72.42  \\
& & LCVAD (Ours)
& \textbf{77.27} \\
\midrule

\multirow{2}{*}{InternVL3.5-8B}
& \multirow{2}{*}{GPT-OSS-20B}
& Baseline
& 76.92  \\
& & LCVAD (Ours)
& \textbf{83.08}  \\
\bottomrule
\end{tabular}
}
\vspace{-8pt}
\end{table}

\begin{table}[t]
\centering
\caption{Effect of experience bank capacity under \textit{Order 1}.}
\label{tab:bank_capacity}
\vspace{-8pt}
\setlength{\tabcolsep}{6pt}
\renewcommand{\arraystretch}{0.95}
\begin{tabular}{lcccc}
\toprule
$\boldsymbol{M_{\max}}$ & 10 & 20 & 30 & 40 \\
\midrule
mAUC & 79.32 & 79.57 & \textbf{83.08} & 81.01 \\
\bottomrule
\end{tabular}
\vspace{-8pt}
\end{table}

\begin{figure}[t]
    \centering
    \includegraphics[width=0.48\textwidth]{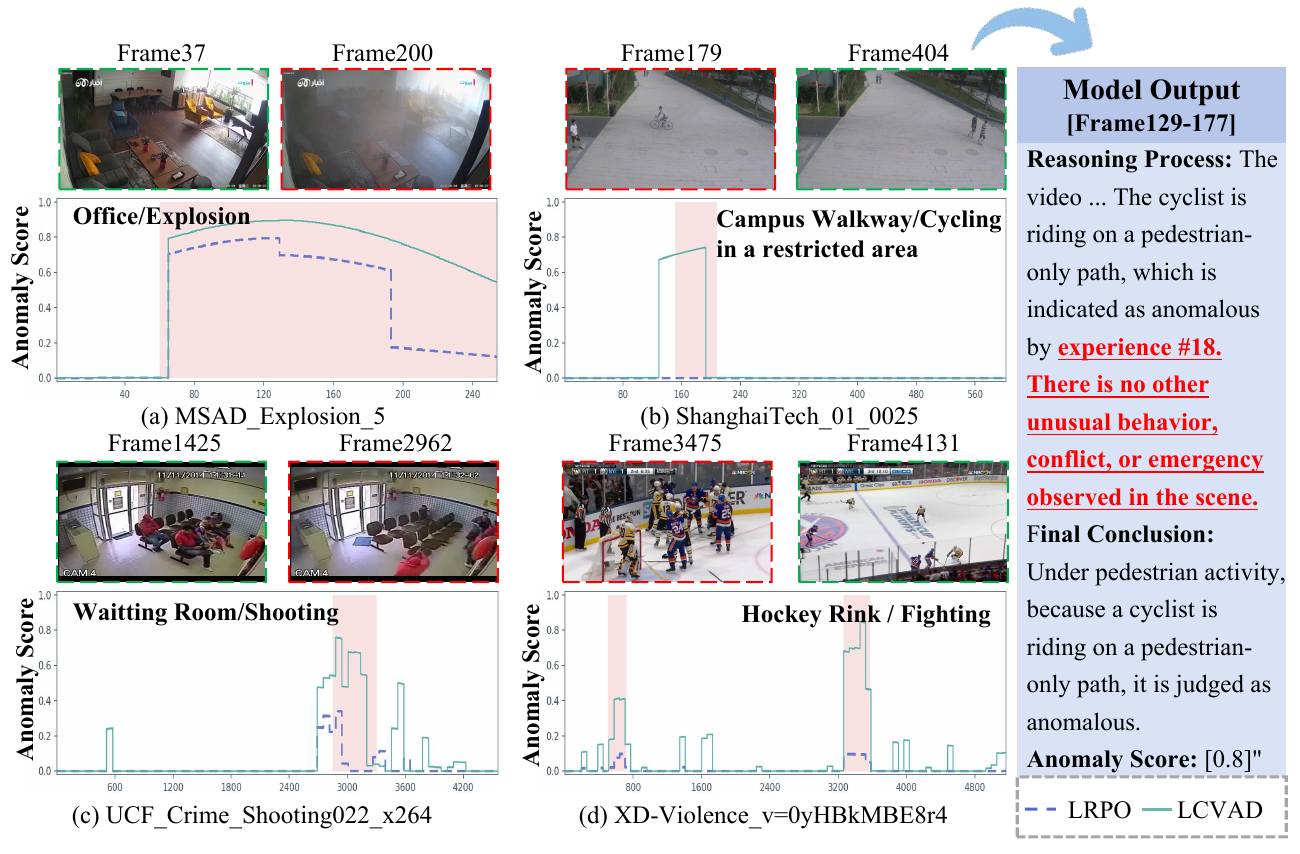}
    \caption{Qualitative comparison across diverse anomaly scenarios. (a–d) Frame-level anomaly score of LRPO and LCVAD on four VAD benchmarks. Pink-shaded regions indicate ground-truth anomalous intervals, and the right panel illustrates an example of principle guided reasoning by LCVAD.}

    \label{fig:curves}
    \vspace{-4mm}
\end{figure}

\begin{figure*}[t]
    \centering
    \includegraphics[width=0.96\textwidth]{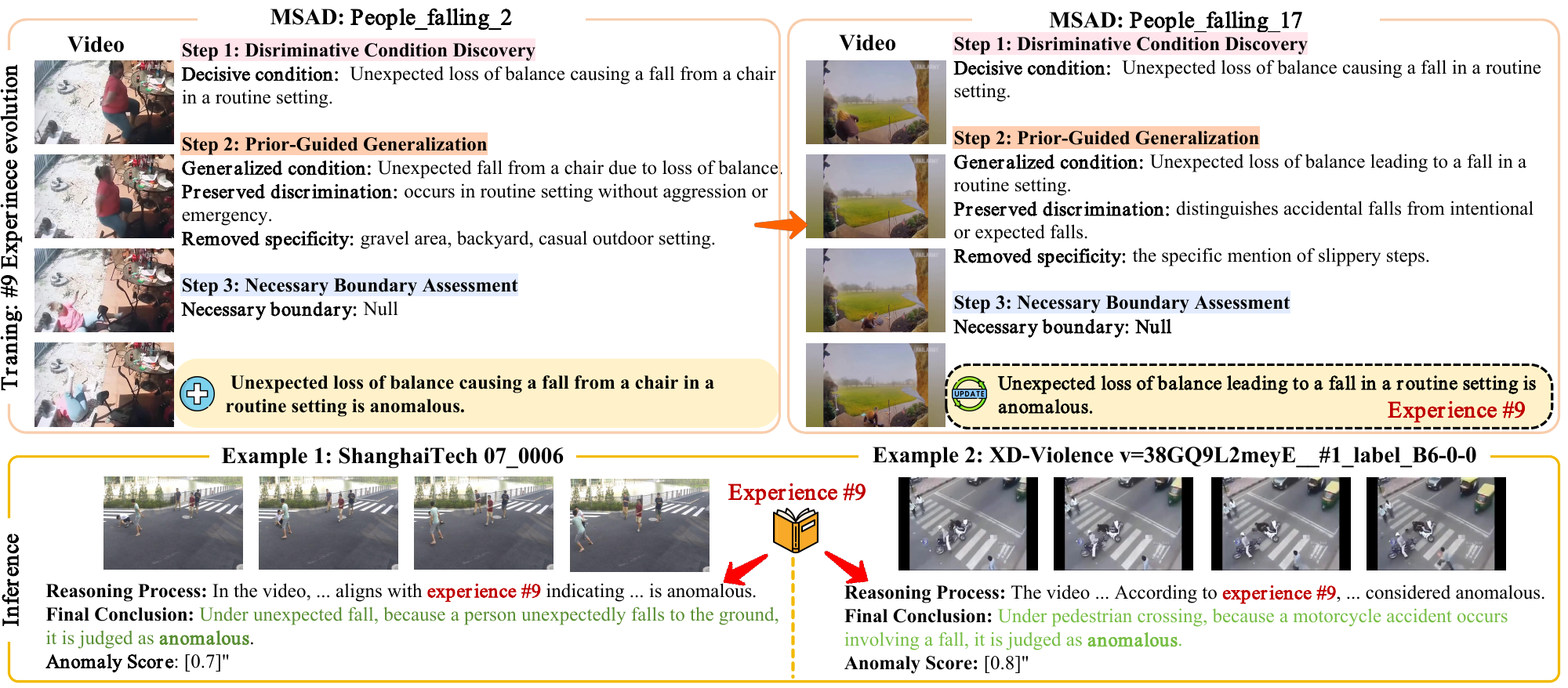}
    \caption{Discriminative principle generalization across heterogeneous tasks. The top panel shows principle induction and refinement on MSAD, while the bottom panel illustrates its reuse on unseen ShanghaiTech and XD-Violence videos.}
    \vspace{-14pt}
    \label{fig:generalization}
\end{figure*}

\begin{figure}[t]
    \centering
    \includegraphics[width=0.48\textwidth]{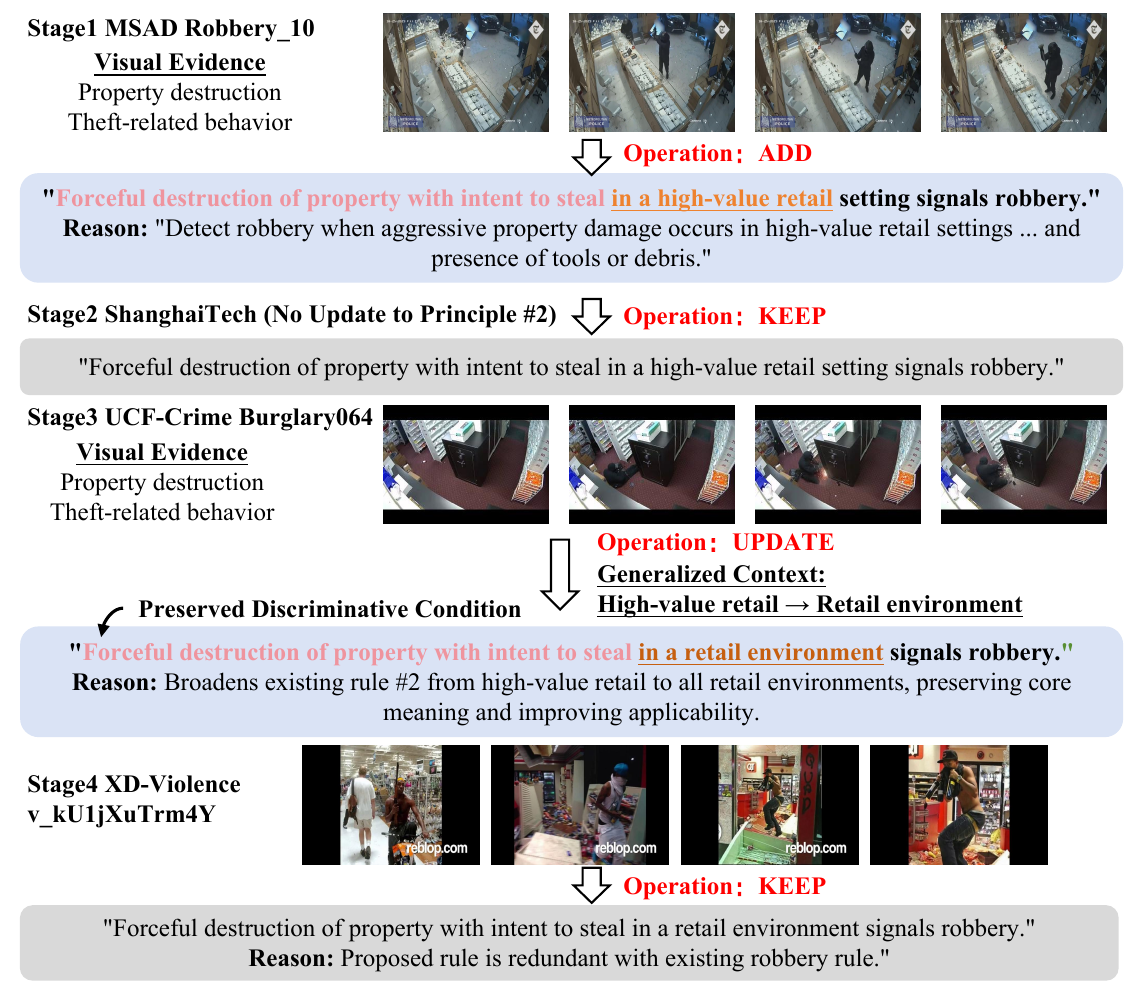}
    \caption{Continual evolution of the experience bank under \textit{Order 1}. LCVAD progressively acquires, generalizes, and selectively preserves discriminative linguistic knowledge.}
    \vspace{-14pt}
    \label{fig:experience_evolution}
\end{figure}

\subsection{Visualizations}
\noindent\textbf{Qualitative Analysis of Cross-Scenario Generalization.}
To investigate the continual anomaly detection capability of LCVAD across diverse environments, we select representative videos from four different benchmarks, covering various surveillance scenes and anomaly categories. As shown in Fig.~\ref{fig:curves}, LCVAD produces more discriminative anomaly responses than LRPO across various events, including explosions, restricted-area cycling, shootings, and physical violence. In particular, LCVAD exhibits stronger responses within anomalous intervals where LRPO provides relatively weak predictions. Moreover, the reasoning examples illustrate how learned linguistic principles guide anomaly judgments in different contexts. These observations suggest that the discriminative principles acquired through continual learning can support anomaly detection across heterogeneous scenarios and anomaly categories.

\noindent\textbf{Qualitative Analysis of Discriminative Principle Generalization.}
Fig.~\ref{fig:generalization} illustrates how LCVAD progressively acquires and refines transferable discriminative principles. Starting from two MSAD training videos, DPIC identifies the essential conditions underlying unexpected falls while removing instance-specific details. The resulting principle is first added to the experience bank and subsequently refined using evidence from another video. Notably, the learned principle is later reused to guide anomaly reasoning on unseen videos from ShanghaiTech and XD-Violence, despite substantial differences in scene context and event appearance. These examples illustrate the ability of LCVAD to acquire, refine, and reuse discriminative linguistic knowledge across heterogeneous tasks.

\par\noindent\textbf{Continual Evolution of Experience Bank.}
Fig.~\ref{fig:experience_evolution} illustrates the continual evolution of discriminative linguistic knowledge across sequential tasks. Starting from MSAD, LCVAD acquires an initial principle concerning property destruction and theft-related behavior. When encountering UCF-Crime, the principle is refined by generalizing its applicability from high-value retail settings to broader retail environments while preserving essential discriminative conditions. Meanwhile, the principle remains unchanged during ShanghaiTech and XD-Violence, with a redundant update rejected in the latter. These observations demonstrate the ability of LCVAD to balance new knowledge acquisition with the preservation of previously learned principles.

\section{Conclusion}
\label{sec:conclusion}
In this paper, we propose LCVAD, a linguistic continual learning framework that enables continual video anomaly detection through evolving linguistic knowledge without parameter updates or historical video replay. Specifically, DPIC derives transferable discriminative principles by preserving essential conditions during generalization, while DPR enhances their reliability through targeted diagnosis and refinement. Experiments on four VAD benchmarks under two task orders demonstrate that L-CVAD improves detection performance while reducing forgetting, highlighting the potential of linguistic knowledge evolution for continual learning across heterogeneous environments.

\section{LLM Usage Statement}
\label{sec:llm}
We used ChatGPT (OpenAI) to assist with language proofreading, grammatical corrections, and improving manuscript clarity. Generative AI tools were also used to assist with certain coding tasks. These tools were not used to generate experimental results, conduct data analysis, or draw scientific conclusions. All AI-assisted content was carefully reviewed and verified by the authors to ensure accuracy and consistency with the research. The authors take full responsibility for the final content of this manuscript.

{
    \small
    \bibliographystyle{ieeenat_fullname}
    \bibliography{main}
}


\maketitlesupplementary
\appendix
This supplementary material provides additional experimental results, implementation details, and qualitative analyses to further support and complement the findings of the main paper. The contents are organized as follows:

\begin{itemize}

\item \textbf{Additional Experimental Setup.}
Section~\ref{sec:experimental_setup} provides dataset descriptions, cross-dataset heterogeneity analysis, and additional implementation details of LCVAD.

\item \textbf{Additional Quantitative Results.}
Section~\ref{sec:add_experimental_analysis} provides additional evaluations, including (1) AP results on XD-Violence, (2) average forgetting analysis, (3) fixed vs. evolving linguistic experiences, (4) the effect of training data size, and (5) complete stage-wise performance.

\item \textbf{Parameter-Based Baselines Implementation.}
Section~\ref{sec:baseline_implementation} describes the experimental settings and implementation details of parameter-based continual learning baselines, including SFT, LwF, EWC, and Joint Training.

\item \textbf{DPR Mechanism Visualization.}
Section~\ref{sec:dpr_visualization} illustrates principle diagnosis and targeted repair through representative examples.

\item \textbf{Experience Bank Analysis.}
Section~\ref{sec:experinece_bank_analysis} presents (1) qualitative comparisons of linguistic experiences and (2) stage-wise experience bank evolution.

\item \textbf{Additional Reasoning Examples.}
Section~\ref{sec:experience_reasoning} presents additional examples of experience-guided anomaly reasoning across four datasets.

\end{itemize}

\section{Additional Experimental Setup}
\label{sec:experimental_setup}
\par\noindent\textbf{Datasets.}
We evaluate LCVAD on four VAD benchmarks:
\textbf{MSAD} \cite{zhu2024advancing} contains 720 videos covering 14 scenarios and approximately 500 camera views. It includes 11 main anomaly categories with 55 detailed types, encompassing both human-related and non-human-related anomalies, such as falls, robberies, traffic accidents, and explosions.
\textbf{ShanghaiTech} \cite{luo2017revisit} consists of 437 surveillance videos captured across 13 campus scenes, containing 130 annotated anomalous events. Typical anomalies include fighting, chasing, and cycling in pedestrian areas, emphasizing context-dependent abnormal behaviors.
\textbf{UCF-Crime} \cite{realad} is a large-scale dataset comprised of real-world videos captured by surveillance cameras. It consists of 1,610 training videos annotated with video-level labels and 290 test videos annotated at the frame level to facilitate performance evaluation. The videos are collected from different scenes and encompass 13 distinct categories of anomalies, including robbery, burglary, arson, shooting, and traffic accidents, across diverse real-world environments.
\textbf{XD-Violence} \cite{Wu2020HLnet} consists of 4,754 untrimmed videos (217 hours) and six types of violent events, which are curated from real-life movies and in-the-wild scenes on YouTube. It covers six anomaly categories: abuse, car accidents, explosions, fighting, riots, and shooting.

\begin{table*}[t]
\centering
\caption{Comparison of scene characteristics and representative anomalies across four VAD benchmarks.}
\label{tab:dataset_comparison}
\setlength{\tabcolsep}{6pt}
\renewcommand{\arraystretch}{1.05}
\resizebox{\textwidth}{!}{
\begin{tabular}{lclccl}
\toprule
\textbf{Dataset}
& \textbf{Videos}
& \textbf{Source}
& \textbf{Domain}
& \textbf{Views}
& \textbf{Representative Anomalies} \\
\midrule

MSAD \cite{zhu2024advancing} 
& 720 & Online Surv. & Multiple
& $\sim$500
& Falling, robbery, traffic accident, explosion \\

ShanghaiTech \cite{luo2017revisit} 
& 437 & Surveillance & Pedestrian
& 13
& Fighting, chasing, cycling \\

UCF-Crime \cite{realad} 
& 1,900 & Online Surv. & Crime
& N/A
& Robbery, burglary, shooting, arson \\

XD-Violence \cite{Wu2020HLnet} 
& 4,754 & Films/Online & Violence
& N/A
& Fighting, riots, explosion, shooting \\

\bottomrule
\end{tabular}
}
\end{table*}

\par\noindent\textbf{Cross-Dataset Heterogeneity.}
Table~\ref{tab:dataset_comparison} highlights the diversity of scenes and anomaly types across the four benchmarks. MSAD covers diverse surveillance environments and anomaly types, while ShanghaiTech focuses on pedestrian activities in campus scenes. UCF-Crime emphasizes criminal events in real-world surveillance, whereas XD-Violence primarily contains violence-related events from diverse video sources. Despite partial overlaps in anomaly categories, these datasets differ considerably in visual contexts and anomaly characteristics. Such heterogeneity provides a challenging setting for evaluating continual knowledge acquisition, retention, and transfer across evolving environments.

\par\noindent\textbf{Additional Implementation Details.}
To ensure stable experience evolution, we allow at most one finalized experience update per training video. All linguistic principles are directly injected into the Learner without retrieval. During training, the Learner and Optimizer use sampling temperatures of 1.0 and 0.2, respectively. During inference, following Ye et al.~\cite{ye2025vera}, we incorporate both scene and temporal context to refine anomaly predictions. The complete training process across four datasets takes approximately 10.8 hours, averaging 2.7 hours per dataset, with the final experience bank containing only 651 tokens.

\section{Additional Quantitative Results}
\label{sec:add_experimental_analysis}

\subsection{Complete Stage-wise Performance Analysis}
Tables~\ref{tab:stage_order1} and~\ref{tab:stage_order2} report the complete stage-wise AUC results under two task orders. LCVAD generally maintains more stable performance on previously learned tasks than LRPO. Notably, under Order 1, LRPO’s ShanghaiTech AUC decreases from 75.21\% to 59.30\%, while LCVAD maintains its performance from 74.27\% to 74.25\%. Similar trends are observed under Order 2, where LCVAD exhibits substantially less performance degradation on ShanghaiTech. These results further support the effectiveness of LCVAD in acquiring new knowledge while preserving previously learned detection capabilities.

\begin{table}[h]
\centering
\caption{Complete stage-wise AUC (\%) results under \textit{Order 1}.}
\label{tab:stage_order1}
\setlength{\tabcolsep}{5pt}
\renewcommand{\arraystretch}{1.05}
\resizebox{\columnwidth}{!}{
\begin{tabular}{llcccc}
\toprule
\textbf{Method} & \textbf{Stage}
& \textbf{MSAD} & \textbf{SH}
& \textbf{UCF} & \textbf{XD} \\
\midrule
LRPO
& After MSAD & 86.32 & 59.74 & 71.11 & 90.82 \\
& After SH   & 85.56 & 75.21 & 71.40 & 91.03 \\
& After UCF  & 85.18 & 62.05 & 72.08 & 90.85 \\
& After XD   & 85.12 & 59.30 & 72.43 & 90.81 \\
\midrule
\textbf{LCVAD}
& After MSAD & 86.10 & 58.44 & 76.78 & 90.96 \\
& After SH   & 88.39 & 74.27 & 77.78 & 91.15 \\
& After UCF  & 87.38 & 75.43 & 78.88 & 91.42 \\
& After XD   & 88.79 & 74.25
& 78.11 & 91.18 \\
\bottomrule
\end{tabular}
}
\vspace{-6pt}
\end{table}

\begin{table}[h]
\centering
\caption{Complete stage-wise AUC (\%) results under \textit{Order 2}.}
\label{tab:stage_order2}
\setlength{\tabcolsep}{5pt}
\renewcommand{\arraystretch}{1.05}
\resizebox{\columnwidth}{!}{
\begin{tabular}{llcccc}
\toprule
\textbf{Method} & \textbf{Stage}
& \textbf{UCF} & \textbf{SH}
& \textbf{XD} & \textbf{MSAD} \\
\midrule
LRPO
& After UCF  & 73.70 & 57.36 & 90.58 & 83.87 \\
& After SH   & 73.06 & 73.41 & 91.09 & 83.13 \\
& After XD   & 74.30 & 73.01 & 90.11 & 86.72 \\
& After MSAD & 71.69 & 61.10 & 88.89 & 83.22 \\
\midrule
\textbf{LCVAD}
& After UCF  & 77.83 & 58.95 & 91.11 & 87.01 \\
& After SH   & 78.66 & 80.54 & 91.37 & 87.20 \\
& After XD   & 77.16 & 78.11 & 90.51 & 87.27 \\
& After MSAD & 78.23 & 79.17
& 91.09 & 86.62 \\
\bottomrule
\end{tabular}
}
\vspace{-6pt}
\end{table}

\subsection{Effect of Training Data Size}
\begin{figure}[h]
    \centering   
\includegraphics[width=0.45\textwidth]{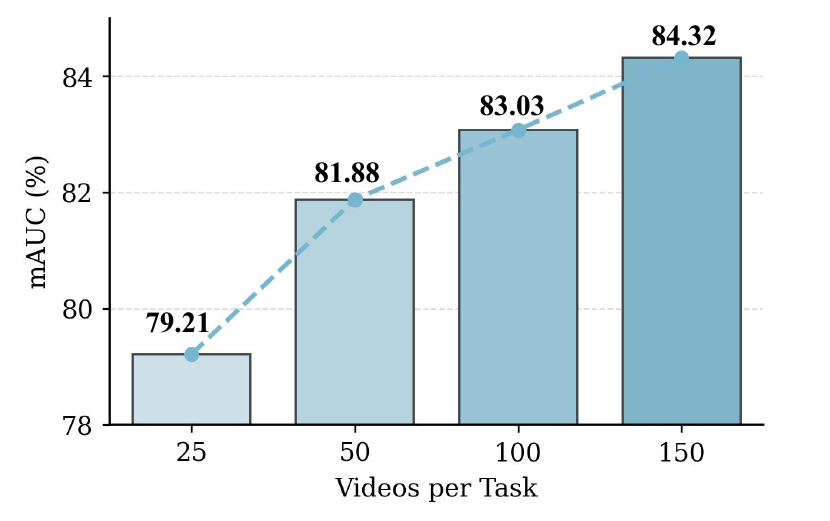}
   \caption{Effect of training data size on mAUC under \textit{Order 1}. Increasing the number of training videos per task from 25 to 150 consistently improves the overall detection performance of LCVAD.}
\label{fig:training_size}
    \vspace{-6pt}
\end{figure}

Fig.~\ref{fig:training_size} investigates the impact of training data size. LCVAD improves mAUC from 79.21\% to 84.32\% as the number of training videos per task increases from 25 to 150, suggesting that additional data facilitates discriminative knowledge acquisition. Considering the increasing computational cost of experience optimization with more training videos, we adopt 100 videos per task as the default setting to balance detection performance and training efficiency.

\subsection{Fixed vs. Evolving Linguistic Knowledge}
Table~\ref{tab:comparison} compares LCVAD with a fixed experience bank containing 30 general anomaly principles directly generated by GPT-OSS-20B \cite{agarwal2025gpt}. Compared with the frozen VLM without linguistic experiences, Fixed Experience improves mAUC from 73.65\% to 80.20\%, suggesting that GPT-OSS-20B possesses useful prior knowledge of anomaly discrimination that can be expressed as linguistic principles. LCVAD further achieves 83.08\% mAUC, outperforming Fixed Experience by 2.88 percentage points. These results highlight the additional benefits of learning and evolving discriminative principles from video feedback beyond relying solely on fixed prior knowledge.
\begin{table}[t]
\centering
\caption{Comparison of fixed and evolving linguistic experiences under \textit{Order 1}. Fixed Experience consists of 30 general anomaly-discriminative principles directly generated by GPT-OSS-20B, which remain unchanged throughout continual learning.}
\label{tab:comparison}
\setlength{\tabcolsep}{2pt}
\begin{tabular}{lccccc}
\toprule
\textbf{Method}
& \textbf{MSAD}
& \textbf{SH}
& \textbf{UCF}
& \textbf{XD}
& \textbf{mAUC} \\
\midrule

InternVL3.5-8B \cite{wang2025internvl3}
& 82.73 & 57.36 & 74.26 & 80.25 & 73.65 \\

Fixed Experience
& 88.43 & 66.62 & 74.63 & 91.13 & 80.20 \\

LRPO \cite{leng2026linguistic}
& 85.12 & 59.30 & 72.43 & 90.81 & 76.92 \\

\midrule

\textbf{LCVAD (Ours)}
& \textbf{88.79}
& \textbf{74.25}
& \textbf{78.11}
& \textbf{91.18}
& \textbf{83.08} \\

\bottomrule
\end{tabular}
\end{table}

\subsection{Additional Forgetting Analysis}
Table~\ref{tab:baseline_af} compares the average forgetting of different continual learning methods under two task orders. Among parameter-based methods, VadCLIP + LwF achieves the lowest AF. LCVAD further reduces AF to 0.65 and 0.60 under Orders 1 and 2, respectively, outperforming both parameter-based methods and LRPO. These results demonstrate the effectiveness of LCVAD in retaining previously acquired detection capabilities.

\begin{table}[t]
\centering
\caption{Comparison of average forgetting (AF$\downarrow$)
under two task orders. Lower AF indicates better
knowledge retention.}
\label{tab:baseline_af}

\setlength{\tabcolsep}{9pt}
\renewcommand{\arraystretch}{1.05}

\resizebox{\columnwidth}{!}{
\begin{tabular}{lcc}
\toprule
\textbf{Method}
& \textit{Order 1}
& \textit{Order 2} \\
\midrule

\multicolumn{3}{c}{\textit{Parameter-Based CVAD}} \\

VadCLIP + SFT & 17.19 & 10.16 \\
VadCLIP + LwF & 7.41 & 6.32 \\
VadCLIP + EWC & 12.10 & 9.22 \\

\addlinespace[3pt]

UR-DMU + SFT & 17.76 & 30.61 \\
UR-DMU + LwF & 8.85 & 19.57 \\
UR-DMU + EWC & 23.81 & 25.37 \\

\midrule

\multicolumn{3}{c}{\textit{Linguistic Continual Learning}} \\

LRPO
& \underline{5.70} & \underline{5.38} \\

\rowcolor{gray!12}
LCVAD (Ours)
& \textbf{0.65} & \textbf{0.60} \\

\bottomrule
\end{tabular}
}
\vspace{-6pt}
\end{table}

\subsection{Additional AP Evaluation on XD-Violence}
Following prior work~\cite{vadclip,leng2026linguistic}, we additionally report Average Precision (AP) on XD-Violence. Table~\ref{tab:xd_ap} compares LCVAD with parameter-based continual learning methods (VadCLIP~\cite{vadclip} and UR-DMU~\cite{zhou2023dual} with SFT, LwF~\cite{li2017learning}, and EWC~\cite{kirkpatrick2017overcoming}) and LRPO~\cite{leng2026linguistic} under two task orders. LCVAD achieves AP scores of 69.15\% and 70.83\%, outperforming LRPO by 0.37 and 4.73 percentage points, respectively. These results further demonstrate the effectiveness of LCVAD under this commonly used evaluation metric.

\begin{table}[t]
\centering
\caption{
Comparison of AP (\%) on XD-Violence under two task orders.
JointTrain serves as an offline reference.
Excluding JointTrain, the best and second-best results
are shown in bold and underlined, respectively.
}
\label{tab:xd_ap}
\setlength{\tabcolsep}{9pt}
\renewcommand{\arraystretch}{1}

\resizebox{\columnwidth}{!}{
\begin{tabular}{lcc}
\toprule
\textbf{Method}
& \textit{Order 1}
& \textit{Order 2} \\
\midrule

\multicolumn{3}{c}{
\textit{Parameter-Based CVAD}
} \\

VadCLIP + SFT
& 68.14 & \underline{69.02} \\

VadCLIP + LwF
& 67.91 & 56.40 \\

VadCLIP + EWC
& \textbf{71.15} & 65.32 \\

VadCLIP + JointTrain
& 72.41 & 72.41 \\

\addlinespace[3pt]

UR-DMU + SFT
& 65.85 & 33.16 \\

UR-DMU + LwF
& 52.03 & 34.36 \\

UR-DMU + EWC
& 67.92 & 35.81 \\

UR-DMU + JointTrain
& 70.31 & 70.31 \\

\midrule

\multicolumn{3}{c}{
\textit{Frozen VLMs}
} \\

ZS CLIP \cite{radford2021CLIP}
& 17.83 & 17.83 \\

LLaVA-1.5 \cite{liu2024improved}
& 50.26 & 50.26 \\

InternVL3.5-8B \cite{wang2025internvl3}
& 52.97 & 52.97 \\

\midrule

\multicolumn{3}{c}{
\textit{Linguistic Continual Learning}
} \\

LRPO \cite{leng2026linguistic}
& 68.78 & 66.10 \\


\rowcolor{gray!12}
LCVAD (Ours)
& \underline{69.15} & \textbf{70.83} \\

\bottomrule
\end{tabular}
}
\vspace{-6pt}
\end{table}

\begin{figure*}[t]
    \centering   
\includegraphics[width=1\textwidth]{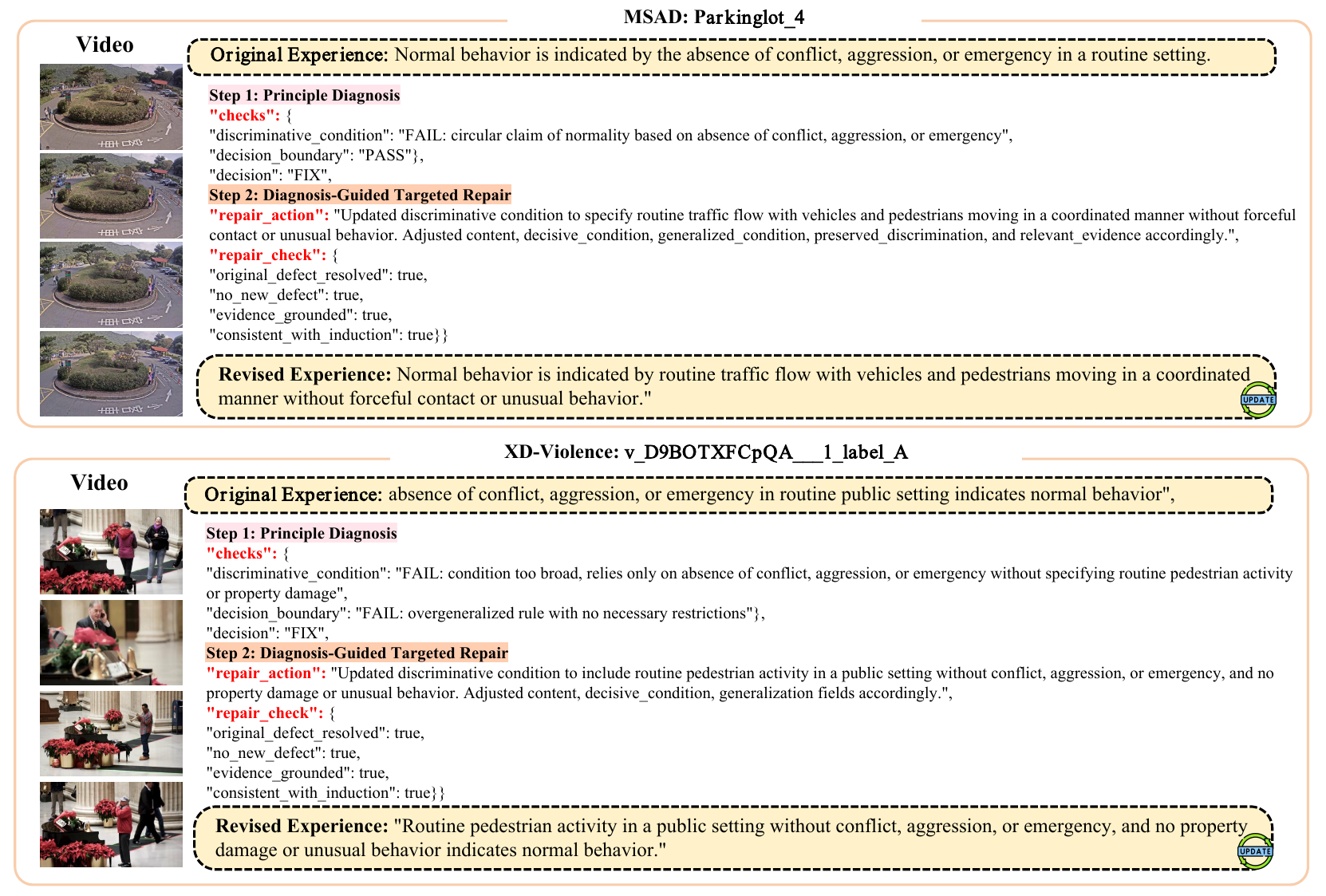}
    \caption{Qualitative examples of DPR-based principle diagnosis and targeted repair on MSAD and XD-Violence. DPR evaluates discriminative condition sufficiency and decision boundary appropriateness, identifies deficiencies in the original principles, and performs targeted repairs. The revised principles incorporate more specific discriminative conditions and, when necessary, appropriate decision boundaries.}
\label{fig:dpr_visualization}
\end{figure*}

\section{Parameter-Based Baselines Implementation}
\label{sec:baseline_implementation}

\par\noindent\textbf{General Settings.}
We adopt VadCLIP \cite{vadclip} and UR-DMU \cite{zhou2023dual} as representative parameter-based VAD backbones, using pre-extracted 1024-dimensional I3D features. All methods follow the same two task orders defined in the main paper. Each task is trained for 10 epochs with a batch size of 64, equally balanced between normal and abnormal samples. Model weights are inherited across tasks, while the optimizer and learning rate scheduler are reinitialized at each stage. The learning rate is reduced by a factor of 0.1 after epochs 4 and 8. We evaluate all four datasets after each stage using the final epoch checkpoint without test-based model selection.
We implement four training strategies for both backbones:

\par\noindent\textbf{Sequential Fine-Tuning (SFT)} sequentially optimizes the model on each incoming task using its original supervised loss, without historical data replay or additional regularization.

\par\noindent\textbf{JointTrain} serves as an offline reference with access to all four training datasets. Each batch contains 16 samples from each dataset, equally balanced between normal and abnormal classes. The dataset-specific supervised losses are equally averaged for optimization. Training runs for 10 epochs, with the total number of updates matched to sequential fine-tuning.

\par\noindent\textbf{Learning without Forgetting (LwF).}
LwF \cite{li2017learning} mitigates catastrophic forgetting by preserving knowledge from previous tasks through knowledge distillation. At each new stage, the model from the previous stage is frozen as a teacher to guide the current model:
\begin{equation}
\mathcal{L} = \mathcal{L}_{\mathrm{sup}}
+ \lambda_{\mathrm{KD}}\mathcal{L}_{\mathrm{KD}},
\end{equation}
where $\lambda_{\mathrm{KD}}=0.5$ for both VadCLIP \cite{vadclip} and UR-DMU \cite{zhou2023dual}. The distillation loss is computed using KL divergence over valid temporal positions and applied only to binary classification outputs. No distillation is performed in the first stage.

\par\noindent\textbf{Elastic Weight Consolidation (EWC).}
EWC \cite{kirkpatrick2017overcoming} mitigates catastrophic forgetting by constraining changes to parameters important for previously learned tasks. We adopt online EWC with a diagonal Fisher approximation:
\begin{equation}
\mathcal{L} = \mathcal{L}_{\mathrm{sup}}
\frac{\lambda_{\mathrm{EWC}}}{2}
    \sum_j F_j(\theta_j-\theta_j^*)^2,
\end{equation}
    where $\lambda_{\mathrm{EWC}}=1000$ for both VadCLIP and UR-DMU. After each stage, the empirical Fisher is estimated from up to 256 randomly sampled training records using squared gradients of the binary MIL likelihood. Parameter importance is accumulated across tasks without decay, and the model parameters are saved as the reference for the next stage.

\par\noindent\textbf{Optimization Details.}
Table~\ref{tab:baseline_settings} summarizes the backbone-specific optimization settings, which remain unchanged across datasets and training strategies. SFT, LwF, and EWC use only current-task data, while Joint Training accesses all tasks simultaneously.

\begin{table}[h]
\centering
\caption{Optimization settings for parameter-based baselines.}
\label{tab:baseline_settings}
\setlength{\tabcolsep}{6pt}
\renewcommand{\arraystretch}{1.05}
\resizebox{\columnwidth}{!}{
\begin{tabular}{lcccc}
\toprule
\textbf{Backbone}
& \textbf{Optimizer}
& \textbf{LR}
& \textbf{Weight Decay}
& \textbf{Seq. Length} \\
\midrule
VadCLIP
& AdamW & $2\times10^{-5}$ & $10^{-2}$ & 256 \\
UR-DMU
& Adam & $10^{-4}$ & $5\times10^{-5}$ & 200 \\
\bottomrule
\end{tabular}
}
\end{table}

\section{DPR Mechanism Visualization}
\label{sec:dpr_visualization}
Fig.~\ref{fig:dpr_visualization} illustrates how DPR diagnoses and repairs deficient linguistic principles. In the MSAD example, DPR identifies an insufficient discriminative condition, where normality is inferred merely from the absence of conflict or emergency. The repaired principle explicitly incorporates coordinated vehicle and pedestrian movements as positive evidence of normal behavior. In the XD-Violence example, DPR identifies deficiencies in both discriminative condition sufficiency and decision boundary appropriateness. The revised principle specifies routine pedestrian activity while excluding property damage and unusual behavior. These examples demonstrate how diagnosis-guided targeted repair improves the specificity of discriminative conditions and clarifies applicability boundaries without introducing unrelated modifications.

\begin{figure*}[t]
    \centering   
\includegraphics[width=1\textwidth]{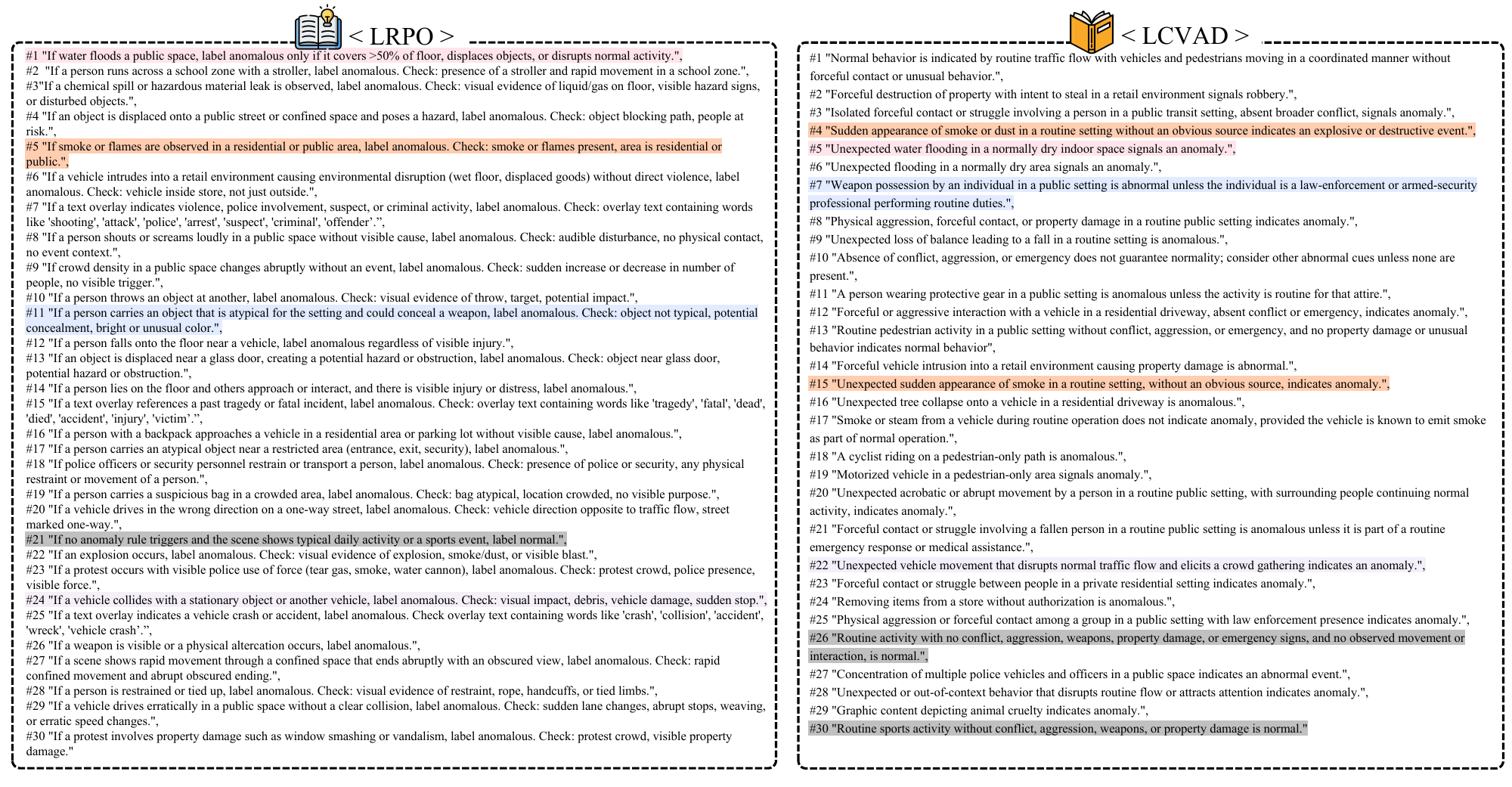}
    \caption{Qualitative comparison of the final linguistic experience banks of LRPO and LCVAD after the fourth task under \textit{Order 1}. Both banks contain 30 experiences. Colored highlights mark selected semantically related content across the two banks to facilitate comparison.}
    \label{fig:experience_comparison}

\end{figure*}

\section{Experience Bank Analysis}
\label{sec:experinece_bank_analysis}
\subsection{Experience Bank Comparison}
Fig.~\ref{fig:experience_comparison} compares the experience banks of LRPO and LCVAD after four tasks. While both methods acquire reusable linguistic knowledge, their principles exhibit different levels of discriminative specificity. For example, LRPO associates the presence of smoke with anomalies, whereas LCVAD additionally considers its sudden appearance and the absence of an obvious source. Moreover, LCVAD incorporates explicit applicability boundaries, such as distinguishing legitimate weapon possession by security personnel from anomalous behavior and recognizing routine sports activities in the absence of aggression or property damage. These examples illustrate how LCVAD emphasizes discriminative conditions and appropriate decision boundaries when formulating transferable anomaly principles.

\subsection{Stage-Wise Experience Bank Evolution}
Fig.~\ref{fig:experience_evolution} illustrates how the linguistic experience bank evolves across four tasks. The bank initially acquires 17 principles from MSAD and gradually expands to 30 after UCF-Crime. As new tasks arrive, LCVAD not only introduces new principles but also refines existing ones, with 4, 2, and 3 principles updated during the subsequent stages, respectively. At the final stage, 26 principles remain unchanged, while three are updated and one is newly added, accompanied by the removal of one existing principle. These results demonstrate that LCVAD supports continual knowledge acquisition and refinement while preserving previously learned principles within a compact experience bank.
\begin{figure}[b]
    \centering   
\includegraphics[width=0.48\textwidth]{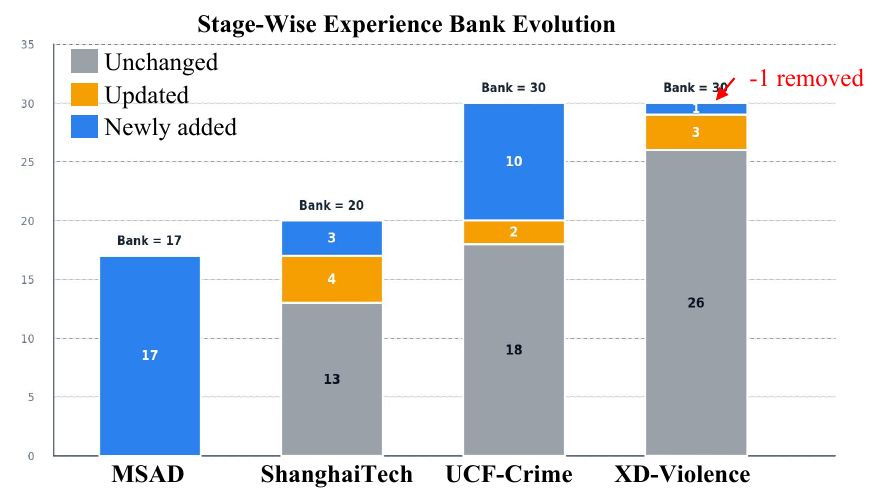}
    \caption{Stage-wise evolution of the LCVAD experience bank under \textit{Order 1}. The bars indicate the numbers of unchanged, updated, and newly added linguistic principles after each task. One principle is removed at the final stage to maintain the maximum bank capacity of 30.}
\label{fig:experience_evolution}
\end{figure}

\section{Additional Reasoning Examples}
\label{sec:experience_reasoning}
\begin{figure*}[t]
    \centering   
\includegraphics[width=1\textwidth]{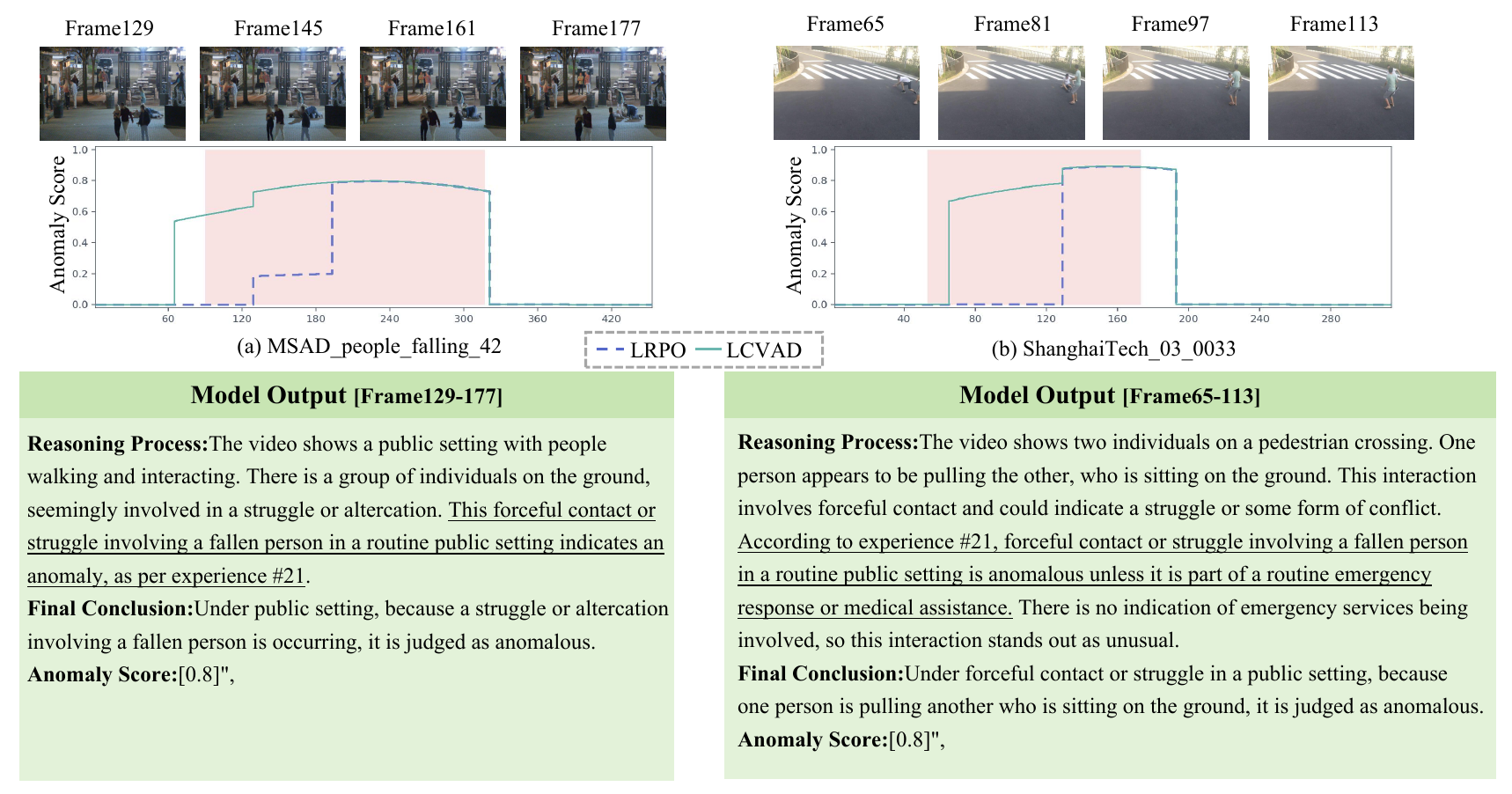}
    \caption{Qualitative examples of experience-guided anomaly reasoning on (a) MSAD and (b) ShanghaiTech. Temporal anomaly scores of LRPO and LCVAD are shown alongside the Learner's reasoning outputs. Pink-shaded regions indicate ground-truth anomalous intervals.}
\label{fig:qualitative_1}
\end{figure*}

\begin{figure*}[t]
    \centering   
\includegraphics[width=1\textwidth]{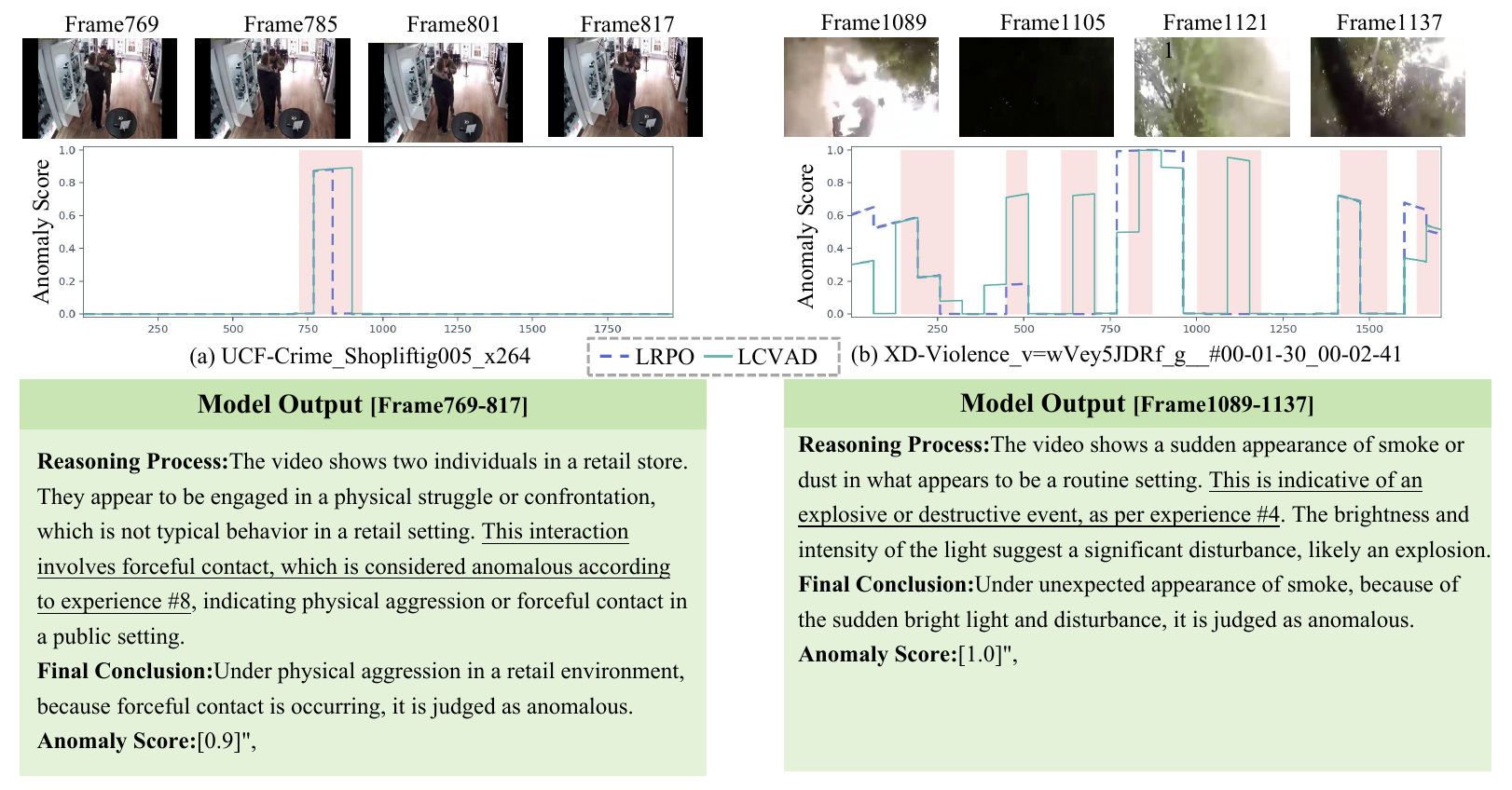}
   \caption{Additional examples of experience-guided anomaly reasoning on (a) UCF-Crime and (b) XD-Violence. Temporal anomaly scores of LRPO and LCVAD are shown alongside the Learner's reasoning outputs. Pink-shaded regions indicate ground-truth anomalous intervals.}
\label{fig:qualitative_2}
\end{figure*}

Fig.~\ref{fig:qualitative_1} and~\ref{fig:qualitative_2} present representative anomaly detection results across four datasets. In MSAD and ShanghaiTech, the Learner references the same linguistic principle (\#21) to identify forceful contact involving a fallen person, illustrating its applicability across different scenes. In UCF-Crime, the Learner identifies physical aggression in a retail environment using principle \#8, while in XD-Violence, it associates the sudden appearance of smoke and intense light with a potential explosive event based on principle \#4. These examples illustrate how learned discriminative principles provide explicit reasoning guidance for recognizing diverse anomalous events across heterogeneous datasets.

\end{document}